\documentclass[conference]{IEEEtran}
\usepackage{times}
\usepackage{amsmath}
\usepackage{graphicx}
\usepackage{helvet}
\usepackage{sansmath}

\usepackage[numbers]{natbib}
\usepackage{multicol}
\usepackage[bookmarks=true]{hyperref}

\pdftrailerid{}
\hypersetup{pdfauthor={}, pdftitle={}, pdfsubject={}, pdfkeywords={}, pdfcreator={}, pdfproducer={}}

\begin{document}

\title{GrowMoE: A Growing Mixture of\\Experts for Lifelong Reinforcement\\Learning of Vision-Language-Action Policies
\unskip}

\author{\authorblockN{Mehmet Turan Yard{\i}mc{\i}}
\authorblockA{Karlsruhe Institute of Technology}}

\maketitle

\begin{abstract}
A robot that learns for years with a fixed-size network runs out of room, or saturates: learning a new task then lowers its success on old tasks. GrowMoE turns each feed-forward layer in the action head of a vision-language-action (VLA) policy into a mixture of experts, where a router selects two experts per call, so capacity can grow without running every expert. Experts start as copies of the original layer, and router and experts are trained by online reinforcement learning (RL) without task labels. The policy adds an expert when three signals about itself, the novelty of its internal features, its competence (its estimated return) and the entropy of sampled actions, all mark it as unsure on an unusually large share of calls; the new expert starts unselected and with zero output, so growth leaves the output of GR00T N1.7 unchanged, bit for bit in 32-bit floating point. Eight experts per block raise the time of a call on one observation from 151 to 214~ms and memory from 6.0 to 13.8~GiB. We specify a two-step evaluation on the household suites LocoManiLab and RobotAgentBench: parity with the policy without experts on 40 tasks, then saturation produced on purpose.

\end{abstract}

\IEEEpeerreviewmaketitle

\section{Introduction}\label{sec:1}

\begin{figure*}[t]
\centering
\includegraphics{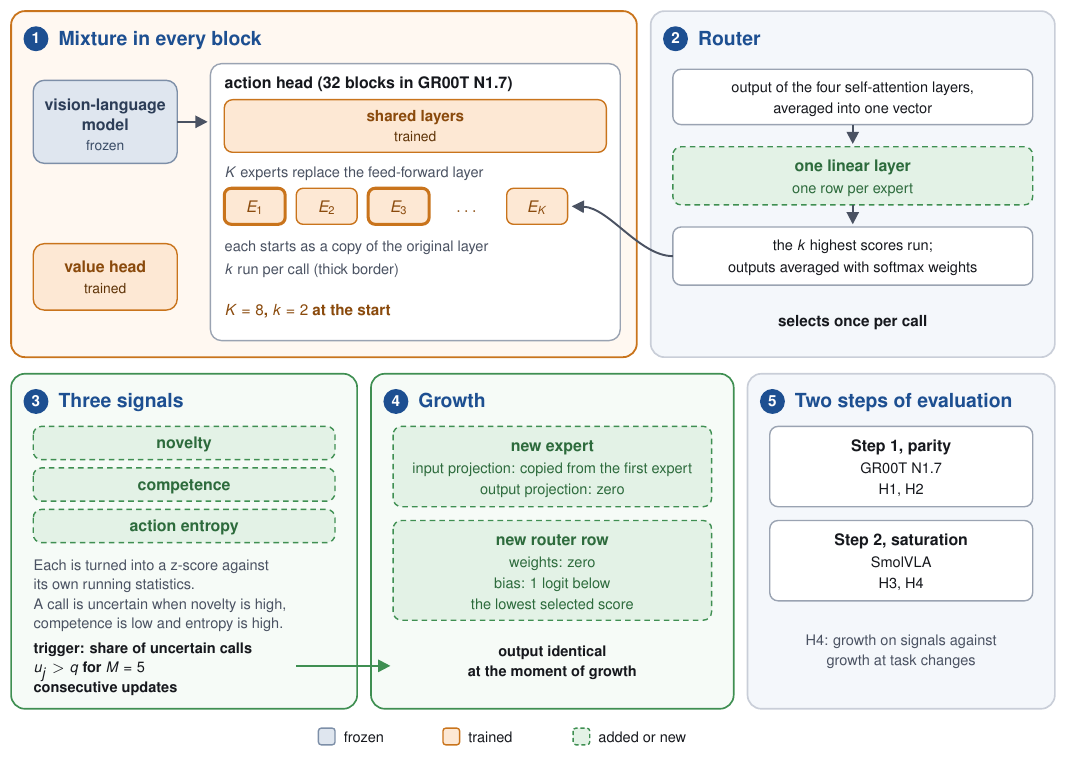}\par\vspace{\baselineskip}
\caption{Overview of GrowMoE. (1) Each feed-forward layer of the action head becomes a mixture of experts. (2) A router selects the experts for each call. (3) Three signals mark calls where the policy is unsure. (4) A new expert is added without changing the output. (5) The evaluation has two steps.}
\label{fig:method}
\end{figure*}

A robot that keeps learning new tasks will at some point have no room left in its network to store them next to the old ones. From then on, learning a new task degrades its ability to solve old ones.

The direct answer is a larger model, but it is slower at every control step and needs more memory, whether or not the current task uses the added capacity.

Large language models avoid the loss of speed with a mixture of experts, in which a router selects a few of a layer's many expert networks for each input~\cite{1701.06538}. We bring this to the action head of a vision-language-action (VLA) policy, with the aim of added capacity at a small rise in the time of one call (Fig.~\ref{fig:method}).

Learning from the robot's own experience brings three requirements. First, the experts have to be trained by reinforcement learning (RL), since a robot working alone has no demonstrations for a task it meets for the first time. Second, capacity has to grow on the policy's own signal, since an open stream of tasks carries no boundaries or labels. Third, the experts should hold skills rather than tasks: we keep fewer experts than tasks and run several at once, so a skill that several tasks need can live in one expert.

Contributions:

\begin{enumerate}
\item A routed mixture of experts in the action head of a VLA policy, designed for online RL on a stream of tasks and using no task label in training or at inference.
\item A growth rule: an expert is added when three signals of the policy all mark it as unsure on an unusually large share of calls over several consecutive updates; the new expert starts unselected and with zero output, so the policy's output is unchanged at growth.
\item An evaluation protocol in two steps on the household benchmark suites LocoManiLab and RobotAgentBench: the first tests whether the experts harm lifelong training, and the second produces saturation on purpose. Both record forgetting and plasticity, the ability of the network to keep learning.
\item Preliminary measurements: on GR00T N1.7, the cost of the experts and growth that leaves the policy's output unchanged; on SmolVLA, the inactive-unit measure.
\end{enumerate}

\section{Related work}\label{sec:2}

Experts inside robot policies. Sparse Diffusion Policy~\cite{2407.01531} replaces the feed-forward layers of a diffusion policy with experts and activates two of them for each task. It selects routers by task identity, in training and at inference. A workshop paper~\cite{2607.20771} places low-rank experts, which start from zero, on the feed-forward layers of the action heads of two VLA policies; its router reads the vision-language model's output, and it trains a fixed set of experts by imitation and reports routing patterns. Another work~\cite{2610.30732} places a sparse mixture of full-width experts in the action head of SmolVLA~\cite{2506.01844}, a compact VLA policy, trains it by imitation and routes each token separately. One work trains a fixed set of routed experts by online RL in a driving VLA policy~\cite{2512.11872}, without a stream of tasks.

Growth for lifelong learning. Net2Net~\cite{1511.05641} introduced growth that preserves the function of a network. Sparse upcycling~\cite{2212.05055} starts a mixture of experts from a model without experts by copying its feed-forward layer into every expert. In supervised learning, one work grew a mixture of experts by splitting its highest-loss expert, but at equal compute a fixed model typically did better~\cite{2106.09563}. CPC~\cite{2601.22475} adds experts to a student policy when the routing share of every expert reaches a cap, and the student learns offline, by distillation from teachers that were trained by RL. CLARE~\cite{2601.09512} adds small adapter layers to a frozen policy when the features of a new task are unfamiliar, and routes without labels at deployment. Its training proceeds in one stage per task, so the boundaries are known, and it uses demonstrations. ResMerge~\cite{2610.41663} trains one small expert per new task by RL on top of a frozen policy and then merges it into the most compatible earlier expert or keeps it as a new one. Of its two frozen policies in simulation, one, OpenVLA-OFT, is a VLA. Experts have been added on a fixed schedule during RL in an open-world environment (Craftax)~\cite{2511.18987}. In supervised learning, one work adds neurons when two internal signals fire together and reads both as signs of a full network~\cite{2604.27031}.

Our method combines three properties: experts in a VLA action head, online RL, and growth on the policy's own signals. Each work above has at most two of them. We do not run CLARE or ResMerge as conditions, since CLARE trains on demonstrations and both add experts at task boundaries they are given; condition (f) (Section~\ref{sec:5}) stands in for growth at known task changes.

Lifelong reinforcement learning of vision-language-action policies. A study of sequential RL fine-tuning~\cite{2603.11653} reports almost no forgetting when the policy is trained through low-rank adapters. In its ablation on LIBERO-Spatial, a suite of the simulated manipulation benchmark LIBERO~\cite{2306.03310}, full fine-tuning forgets 40.9~percentage points, against 0.3 with the adapters. Like the full fine-tuning of that study, the RL recipe of Section~\ref{sec:4.1} updates full weight matrices without adapters. We therefore expect forgetting in our setting too.

Routing has known risks under reinforcement learning. In one study, on-policy agents with learned routers kept little of earlier tasks over a task stream, and agents with routing that runs only the highest-scoring experts trained poorly~\cite{2406.18420}. Our router works this way (Section~\ref{sec:4.2}), since it keeps the number of experts that run in a call fixed as experts are added. When the router's mixing weights shift during a policy update, the measured divergence between the old and the updated policy can be misestimated, as shown for dense softmax routing~\cite{2611.02613}; Section~\ref{sec:4.2} covers our router. Hypothesis H1 (Section~\ref{sec:5}) tests for these risks.

\section{Problem statement}\label{sec:3}

A pretrained VLA policy is trained with online RL on tasks that arrive one after another, with a reward of 1 for a success and 0 otherwise. Task labels and task changes stay hidden from the policy; the embodiment, and with it the suite, is visible through the embodiment-specific layers for state and actions.

We call the policy saturated when learning a new task lowers its success on old tasks under an unchanged training setup. Let $S_{i,j}$ be the success rate on task $j$ after training up to task $i$, in a stream of $T$ tasks~\cite{2603.11653}. For every task $j$ we measure its success right after it is learned, $S_{j,j}$, and its forgetting, $S_{j,j} - S_{T,j}$, whose mean over the first $T - 1$ tasks that study calls negative backward transfer.

Our question is how the policy's capacity can grow during the stream so that new tasks stop overwriting old ones, while the time of one call rises little.

\section{Method}\label{sec:4}

\subsection{Base}\label{sec:4.1}

The base policy is the released model GR00T N1.7; GR00T N1 is described in~\cite{2503.14734}. In GR00T N1.7, the vision-language model turns the camera images and the instruction into features; the action head first passes these features through four self-attention layers and then through a transformer of 32 blocks, which turns random noise into a chunk of actions in four passes. The policy also reads the robot state (in LIBERO, 8 values for the gripper's pose and opening), which the action head encodes with a small network. Each block has a feed-forward layer that maps 1536 to 6144 units and back, and one call of the policy produces one chunk. We train GR00T N1.7 with a public RL recipe~\cite{rlinf,rlinf2026code} that uses proximal policy optimization (PPO)~\cite{1707.06347} and in which the robot executes the first 16 actions of each chunk before the next call. We train the action head and a value head and keep the vision-language model fixed.

\subsection{Experts and router}\label{sec:4.2}

In every block, a mixture of $K$ experts replaces the feed-forward layer, and $k$ of them run in each call; we start with $K$ = 8 and $k$ = 2. An expert is a feed-forward layer of the same shape, and at the start each expert is a copy of the original layer. Each block has a router, a single linear layer. Its input is the output of the four self-attention layers for the current observation and instruction, averaged over tokens into one vector and normalized; it gives one score per expert. The $k$ experts with the highest scores run, and their outputs are averaged with weights from a softmax over the $k$ scores:

\begin{equation}
y = \sum_{i \in S} g_i\, E_i(x), \qquad g_i = \frac{\exp(r_i)}{\sum_{j \in S} \exp(r_j)}, \qquad r = W h + b,
\end{equation}

\noindent where $x$ is the input of the layer, $E_i$ is expert $i$, $h$ is the averaged vector, $W$ and $b$ are the weights and bias of the router, and $S$ is the set of the $k$ experts with the highest scores. $W$ starts from a truncated normal distribution with standard deviation 0.007, and $b$ at zero. Since the weights sum to one and the experts start equal, the output at the start is that of the original layer up to rounding (Section~\ref{sec:6}).

The router is trained by the loss of the RL algorithm. Each expert's output is multiplied by its weight, and the gradient reaches the router through that weight. While the experts are still equal, the output does not depend on the selection, and this gradient is zero. An auxiliary load-balancing loss, of the kind used for sparsely gated mixtures of experts in~\cite{1701.06538}, moves the router in that phase. Our loss takes the form of Switch Transformers~\cite{2101.03961}:

\begin{equation}
L_{\mathrm{bal}} = K \sum_{i=1}^{K} f_i\, P_i,
\end{equation}

\noindent where $f_i$ is the share of selections on a batch that go to expert $i$ and $P_i$ is the mean probability of expert $i$ under a softmax over all $K$ scores. The total loss adds $L_{\mathrm{bal}}$, averaged over the 32 blocks, with weight 0.01 throughout training. It grows when the router sends most inputs to a few experts. Minimizing it spreads the inputs, and experts that receive different inputs then train apart.

The router selects once per call, so every pass within the call uses the same experts. The router reads the output of the four self-attention layers, which train with the action head, so its input for an observation can shift between a rollout and the update on it.

Experts could be made narrower than the layer to save memory, but a narrow expert cannot start as a copy of the layer. A narrow expert could only be added beside the layer with zero output, as in~\cite{2607.20771}, which leaves the original layer shared by every task; we replace the layer with full copies, so no part of it stays shared.

\subsection{Growth}\label{sec:4.3}

The policy computes three signals about itself at every call. Novelty is measured by random network distillation~\cite{1810.12894}, with 128 outputs per network, four Adam steps of the predictor per update at a learning rate of 0.001, and the mean squared difference of the two outputs as the score. Both networks read the input of the value head: the output of the four self-attention layers (Section~\ref{sec:4.1}), averaged over tokens and concatenated with the encoded robot state. These layers and the state encoder train with the action head, and the predictor, which trains online, follows their change. Competence is the value head's estimate of the expected return, so novelty and competence are computed from the same features. We sample eight action chunks for the same observation, of which the robot executes the first; sampling several chunks per observation follows~\cite{2510.09459}. Only the executed chunk enters the PPO update; the other seven serve only the entropy signal. The vision-language model runs once per call; the action head samples the eight chunks in one batch. Action entropy is the spread of these samples: for the first action of each chunk, we take the logarithm of the standard deviation across the samples in each action dimension and average these logarithms over the dimensions. Each signal $v$ is turned into a z-score against its own running statistics:

\begin{equation}
z = \frac{v - m}{s},
\end{equation}

\noindent where $m$ and $s$ are exponential moving averages of the mean and standard deviation of $v$. The statistics are updated at every call with a decay of 0.99, starting from the first batch.

Novelty and entropy are flagged when $z > 1$, competence when $z < -1$. A call is uncertain when all three signals are flagged. An update is one epoch of the recipe: one batch of rollouts and the policy updates on it. A new expert is added to every block at once at update $t$ when

\begin{equation}
u_j > q \quad \text{for } j = t - M + 1, \dots, t, \qquad M = 5,
\end{equation}

\noindent where $u_j$ is the share of uncertain calls in update $j$ and $q$ is the 99th percentile of $u_j$ over the first task of condition (a) (Section~\ref{sec:5}), on the same stream and seed, before saturation can begin, set separately for GR00T N1.7 and SmolVLA. Since $q$ is the 99th percentile of $u_j$ on that task, a single update of that task exceeds $q$ with probability 0.01. After each growth the count of consecutive updates starts again, so the next growth needs $M = 5$ new updates with $u_j > q$. Each signal alone would also fire where the policy has enough capacity: high novelty alone includes new states where the policy already succeeds, low competence alone includes familiar states that need more training, and high entropy alone includes familiar states with several solutions.

A new expert copies the input projection of the first expert, the weights that map 1536 to 6144 units in GR00T N1.7. Its output projection is set to zero, so its output is zero for every input. In a gated layer, as in SmolVLA, a new expert copies both input projections and its output projection is zero. It gets one new row in the router, with zero weights and a bias 1 logit below the lowest score of any expert selected on the last batch, so the router leaves the new expert unselected at first and the old experts keep their mixing weights.

At the moment of growth, the policy's actions are thus the same as before, and the PPO ratio of new to old action probabilities starts at 1. The load-balancing loss takes a softmax over all scores, the new row included, so its gradient pushes the score of the new expert up. Growth stops at the largest number of experts per block that fits in graphics processing unit (GPU) memory.

\subsection{Training on new experience only}\label{sec:4.4}

The main variant, condition (c) in Section~\ref{sec:5}, learns from new experience only. It leaves out replay of old tasks, distillation toward old outputs and any penalty on the distance to the old policy. Protection of old tasks is meant to come from the architecture: the new parts of a task can be routed to experts that old tasks leave unused.

The experts, the router and the shared layers of the action head, those outside the mixtures, train at a learning rate of \mbox{5e-7} on GR00T N1.7, one tenth of the recipe's; condition (a) trains at the same rate. In Step 2, SmolVLA trains at \mbox{5e-6}, the rate of its run in Section~\ref{sec:6}. Every selected expert is trained, old ones included, and condition (d) in Section~\ref{sec:5} measures the forgetting this causes.

\section{Hypotheses and evaluation}\label{sec:5}

A large pretrained VLA policy may have room to spare on a stream of 40 tasks, leaving growth nothing to add, so the evaluation has two steps.

Conditions. (a) No experts. (b) A fixed set of $K$ = 8 experts with $k$ = 2, the configuration of Sparse Diffusion Policy~\cite{2407.01531}, without growth. (c) Experts with growth, which is GrowMoE. (d) Condition (c) with the shared layers frozen and, after each growth, the experts present before it frozen; before the first growth, the $K$ initial experts train. (e) Condition (a) with a Kullback-Leibler penalty, with coefficient 0.01, from the current policy to the policy at the start of the stream, estimated per sampled denoising step from the log-probabilities of the two policies; 0.01 is the value in the recipe's configuration~\cite{rlinf2026code}, whose actor does not apply the term, so we add it. (f) Condition (c) with one expert added in every block at each change of task, by the rule of Section~\ref{sec:4.3}, in place of the signals. (g) Condition (a) with low-rank adapters of rank 32 on the action head. Only condition (f) is told when the task changes. Condition (b) separates routing from growth. A fixed set as large as the final set of (c) is not run, since it would need from the first task the memory that growth adds only when the signals call for it. Condition (e) is the usual remedy that adds no capacity. Condition (g) is sequential fine-tuning through low-rank adapters, which in the study of~\cite{2603.11653} often outperforms methods designed for continual RL; rank 32 and the learning rate \mbox{2e-5} are that study's defaults, and the adapters sit on all linear layers of the action head. We train three seeds per condition in each step, as in~\cite{2603.11653}; Step 1 runs conditions (a) to (g), and Step 2 runs (a), (b), (c), (d), (f) and (g).

Step 1, parity. GR00T N1.7 is trained in simulation on a stream of 40 tasks, 20 drawn at random from each of two benchmark suites. Every condition sees the same 40 tasks in the same recorded order. If the compute budget ends before the last task, every condition stops at the same task, so the comparison stays paired. As in~\cite{2603.11653}, which gives every task the same fixed budget, every task trains for the same number of updates $U$, and the paired cut rule decides where the stream stops. $U$ is measured once per step, on the first task in condition (a): it is the update at which that task's training success first reaches its highest value within the training length of the RL recipe of that policy~\cite{rlinf2026code}. In Step 1, each task is evaluated when its training ends, and every task at the end of the stream, by its suite's own protocol: in LocoManiLab 20 trials per seen task and 10 per unseen task or scene, in RobotAgentBench 30 per task. LocoManiLab~\cite{2610.30876} contains 234 household tasks in which the Unitree G1 humanoid walks and manipulates. RobotAgentBench~\cite{2610.34649} has household tasks for a mobile robot with two arms.

H1. Condition (c) reaches at least the success of condition (a) right after each task is learned and loses at most as much success by the end of the stream. Condition (c) passes when, over tasks and seeds with 10,000 bootstrap resamples, the paired 95\% interval of the success difference (c) minus (a) lies above minus 5~percentage points and that of the loss difference lies below plus 5~percentage points.

H2. During training on the stream, the relative rise in call time stays below one third of the relative rise in memory as experts are added, and the memory added per expert stays constant within 10\%. Call time excludes the eight samples and the novelty network, reported separately; Table~\ref{tab:1} gives the values before training.

Step 2, saturation. This step uses SmolVLA, which has about 450 million parameters, against the 1.62 billion of the GR00T N1.7 action head alone. SmolVLA is one of the policies evaluated in LocoManiLab~\cite{2610.30876}, and Step 2 uses the LocoManiLab tasks. We expect a smaller policy to saturate sooner. SmolVLA's action head has 16 layers of width 720 with feed-forward layers of 2048 units and samples a chunk in 10 denoising steps. Step 2 keeps $K$, $k$, the signals and the growth rule, and freezes SmolVLA's vision-language model. It is trained, as condition (a), on new tasks one after another until it is saturated, the point where the mean success on earlier tasks has fallen by at least 10~percentage points from its value right after they were learned; the stream has at most 30 tasks, the longest in~\cite{2603.11653}. Each task trains for $U$ updates, measured as in Step 1, and after each task every earlier task is evaluated again, as in~\cite{2603.11653}, so the saturation criterion can stop the stream. Here $U$ is sought within at most 200 updates, the length of the SmolVLA run in Section~\ref{sec:6} (Inactive units), since no RL recipe for SmolVLA gives a training length.

H3. In the saturated state, the loss of success on old tasks is smaller in condition (c) than in condition (a): the paired 95\% interval of the loss difference (a) minus (c) lies above 0.

H4. Condition (c) adds fewer experts than condition (f) and reaches at least its success by the criterion of H1. Since (f) stops at the same GPU memory limit, H4 is tested in Step 2, where growth should fire and experts are much smaller.

Measures. After each task we record the two quantities of Section~\ref{sec:3}, the number of experts, the experts each task selects, call time and memory. We also record two measures of plasticity of the action head. One is the effective rank of the features of the last block of the action head on the fixed batch below: the smallest number of singular values whose sum reaches 99\% of their total~\cite{2010.14498}. The other is the share of inactive units. A unit counts as inactive when its mean absolute activation on a fixed batch of 256 observations, drawn once before training from the initial states of every task of the stream, is at most 0.025 times its layer's average.

If H1 or H3 fails. A failure of H1 would show that the experts disturb RL training before capacity runs short; condition (b) would show whether routing or growth causes it. If H1 holds and H3 fails, forgetting in the saturated state may have another cause than missing capacity, such as the shared layers, which every task trains and condition (d) freezes.

\section{Preliminary measurements}\label{sec:6}

Every test is in simulation.

Replacing the layer preserves the function. On GR00T N1.7 in 32-bit floating point, we replaced the feed-forward layers in all 32 blocks of the action head with mixtures of four experts. With one expert active, the output of the action head is identical bit for bit to that of the original policy. Here each selected expert ran on the whole batch; when each runs only on its own part, the order of the arithmetic changes and the actions differ by at most \mbox{1.9e-7}. With two experts active, the actions differ from those of the original policy by at most \mbox{2.1e-7}, for action values that reach 1, because the two weights sum to one only up to rounding.

Growth preserves the function. We then added a fifth expert to every mixture. With the same sampling noise, the output of the action head is identical bit for bit before and after. The router left the new expert unselected on the batch used to set the new expert's router bias and on eight held-out observations of the same suite, all with placements absent from that batch.

Cost. Table~\ref{tab:1} gives the time and peak memory of one call on one observation on an NVIDIA V100 GPU. Eight experts in all 32 blocks add (from unrounded medians) about 63~ms and 7.9~GiB. Sixteen add about 62~ms and 16.9~GiB. This added time, 60 to 63~ms, barely changes with the number or width of the experts, so it is per-call work of the mixture layers, not the experts' arithmetic. In an earlier run with eight observations per call, 32 experts per block ran out of the GPU's 32~GiB; at 1.13~GiB per added expert (Table~\ref{tab:1}), at one observation per call they would need about 41~GiB. Eight experts of one eighth width add almost no memory (0.003~GiB), since together they are the size of the layer they replace. In the same measurement, sampling eight chunks instead of one per observation, as action entropy does (Section~\ref{sec:4.3}), raised the time of a call from 151 to 161~ms without experts and from 214 to 221~ms with eight experts per block, and peak memory by less than 0.03~GiB.

\begin{table}[t]
\centering
\caption{Time of one call on one observation (median of 10 calls) and peak GPU memory, weights stored and computed in 16-bit floating point; in rows with experts, two experts per block are active and the router is untrained.}
\label{tab:1}
\begin{tabular}{lccc}
\hline
Experts per block & Expert width & Time & Memory\\
\hline
None (original policy) &  & 151 ms & 6.0 GiB\\
8 & full & 214 ms & 13.8 GiB\\
16 & full & 214 ms & 22.8 GiB\\
8 & one eighth & 211 ms & 6.0 GiB\\
\hline
\end{tabular}
\end{table}

Inactive units. We trained SmolVLA with online RL on seven long-horizon tasks of LIBERO, for 200 updates with one training seed. The share of inactive units in the feed-forward layers of its action head stayed at 0.000. To check the measure, we silenced 128 units by setting one of the two input weight vectors of each to zero (a unit of the SmolVLA layers, unlike the GR00T layers, multiplies two projections of its input), and the measure flagged all 128.

\section*{Use of language models}
Language models helped draft and edit the text and write code; all content was checked before submission.

\bibliographystyle{plainnat}
\bibliography{references}

\end{document}